\documentclass[letterpaper,journal,twocolumn,10pt]{IEEEtran}
\usepackage{amsmath,amssymb,amsthm}
\usepackage{graphicx}
\usepackage{booktabs}
\usepackage{cite}
\usepackage{xcolor}
\usepackage[hidelinks]{hyperref}
\newtheorem{proposition}{Proposition}

\begin{document}

\title{How a Small Pose Term Removes the Local Minima of Image-Based Visual Servoing: A Saddle-Node Analysis of Hybrid 2D/3D Control}

\author{A. H. Abdul Hafez%
\thanks{Manuscript received Month DD, YYYY; revised Month DD, YYYY.}%
\thanks{This work has been submitted to the IEEE for possible publication. Copyright may be transferred without notice, after which this version may no longer be accessible.}%
\thanks{A. H. Abdul Hafez is with the Department of Computer Science, College of Computer Science and Information Technology, King Faisal University, Al-Ahsa, Saudi Arabia (e-mail: aabdulhafiz@kfu.edu.sa).}}

\markboth{IEEE Robotics and Automation Letters. Preprint Version. Accepted Month, Year}%
{Abdul Hafez: Saddle-Node Analysis of Hybrid 2D/3D Visual Servoing}

\maketitle

\begin{abstract}
Hybrid visual servoing laws that weight an image-point error together with a pose error are observed to avoid the local minima of image-based visual servoing (IBVS), but no analysis explains why or states how much pose weight is needed. We study the law that minimises $E_h=\tfrac12\|\mathbf s-\mathbf s^*\|^2+\tfrac{\rho}{2}(\|\mathbf t\|^2/\bar Z^2+\theta^2)$ by a weighted Gauss--Newton step, and show that it is a gradient flow of $E_h$ for every $\rho>0$. We prove that every nondegenerate IBVS local minimum survives for small $\rho$, so a positive threshold is unavoidable. We then combine two equilibrium searches, which together reproduce the certified equilibrium counts of known benchmark cases, with pseudo-arclength continuation in $\rho$. In all tested geometries, each IBVS local minimum is destroyed in a saddle-node bifurcation with a specific nearby saddle, at $\rho$ between $1.9\times10^{-5}$ and $7.6\times10^{-4}$. The far saddles linked to camera retreat persist to 6--70 times the fold, at most $\rho\approx1.5\times10^{-2}$, and leave through the $180^\circ$ cut locus of the rotation error. We also report a local minimum confined to a 1\% window of $\rho$ near $180^\circ$ rotation and a rare collision with an object point. The fold stays below $\rho=0.1$ under depth-estimation errors of up to $\pm30\%$, and runs at twice the fold or more reach the goal under 3-pixel image noise. In a robot-in-the-loop simulation of a 7-DOF arm with image processing, pose estimation, latency and calibration errors, IBVS stops at the predicted minimum in all three tested geometries under nominal calibration, while the hybrid law with $\rho=0.1$ or $1$ converges from every start, including all runs under random calibration errors, once the pose estimator is guarded against drifting to a wrong solution. From random starts, the share of trapped runs falls to zero at the fold, while weights above 1 let points leave the image as in PBVS. This gives the design range $0.1\le\rho\le1$ and explains the empirical success of hybrid schemes.

\end{abstract}

\begin{IEEEkeywords}
Visual servoing, sensor-based control.
\end{IEEEkeywords}

% ============================================================================
% Body of the RA-L draft. Included by main.tex (IEEEtran) and preview.tex (article).
% Comments starting with TODO mark points the author must check or decide.
% ============================================================================

\section{Introduction}

\IEEEPARstart{I}{mage-based} visual servoing (IBVS) regulates image features directly and keeps them in view, but it can converge to local minima of the image error and can drive the camera far from the straight Cartesian path, while position-based visual servoing (PBVS) follows that path but may lose the target from the field of view~\cite{chaumette1998potential,chaumette2006visual}. Hybrid schemes combine the two. They decouple the degrees of freedom~\cite{malis1999,corke2001}, switch between controllers~\cite{gans2007}, or fuse the 2D and 3D errors in a single weighted objective~\cite{hafez2006,hafez2007,hafez2008,hafez2013,hafez2014,kermorgant2011visibility,kermorgant2014}.

For the weighted-fusion family, stability is known only locally. Kermorgant and Chaumette report that all 9900 simulated servoings of their visibility scheme converged to the desired pose~\cite{kermorgant2011visibility}, and they state that global stability cannot be proven when the feature vector is larger than the number of controlled degrees of freedom~\cite{kermorgant2014}. The earlier argument that hybrid costs have no local minima~\cite[Sec.~IV]{hafez2007} assumed that at an equilibrium each error block lies in the kernel of its own transposed Jacobian, whereas the equilibrium condition only requires the weighted sum of the two gradient terms to vanish (Section~\ref{sec:formulation}). The empirical success of these schemes therefore lacks an explanation, and no result states how much 3D weight is needed.

The tools to answer this question now exist for IBVS. Colotti \emph{et al.} computed every equilibrium of image-point IBVS with computer algebra and classified their stability~\cite{colotti2024,colotti2023thesis}. Pascual-Escudero \emph{et al.} characterised the singularities of the perspective-four-point problem and exhibited genuine IBVS local minima near them~\cite{pascual2021}. Stability of 3D-feature servoing~\cite{costanzo2022} and global stability for a cylinder target~\cite{colotti2025cylinder} have also been established. None of these works treats a hybrid cost.

This letter studies how the equilibria of a weighted hybrid law change as the 3D weight $\rho$ grows from zero, which is exactly the IBVS limit. Its contributions are:
\begin{itemize}
  \item We write the hybrid law as a weighted Gauss--Newton step and show that it is a gradient flow of the hybrid cost for every $\rho>0$, with a positive-definite metric. We prove that every nondegenerate IBVS local minimum survives for small $\rho$, so a positive threshold is unavoidable.
  \item On four benchmark geometries of~\cite{colotti2024}, whose certified equilibrium counts we reproduce, and on one geometry of~\cite{pascual2021}, every IBVS local minimum is destroyed in a saddle-node bifurcation with a specific nearby saddle, at $\rho$ between $1.9\times10^{-5}$ and $7.6\times10^{-4}$.
  \item The far saddles associated with camera retreat persist well beyond the fold, up to $\rho\approx1.5\times10^{-2}$, and leave through the $180^\circ$ cut locus of the rotation error. Hence there are two thresholds; the second is 6 to 70 times the first.
  \item We report two exceptions: a local minimum that exists only in a 1\% window of $\rho$ near $180^\circ$ rotation, and a rare collision of the camera with an object point. Both bear on any certified region of attraction.
  \item The fold remains below $\rho=0.1$ under depth-estimation errors of up to $\pm30\%$, and runs at twice the fold or more reach the goal under 3-pixel image noise. From random starts, the share of trapped runs falls to zero at the fold, while weights above 1 let points leave the image as in PBVS. This gives the design range $0.1\le\rho\le1$.
  \item In a robot-in-the-loop simulation of a 7-DOF arm with image processing, PnP, latency and calibration errors, on three geometries, IBVS stops at the predicted minimum, while the hybrid law at $\rho=0.1$ and $1$ converges from all 220 basin starts, and at $\rho=0.1$ in all 192 runs under eight random calibration errors per case, provided the pose estimator is safeguarded against drifting to a wrong PnP solution. Arm workspace limits can hide the minimum, and calibration errors can remove shallow ones, so IBVS's behaviour depends on unknowns that the hybrid law makes irrelevant.
\end{itemize}

\section{Hybrid Law and Its Equilibria}\label{sec:formulation}

\subsection{Errors, cost and control law}
Let $(\mathbf t,\mathbf R)\in\mathbb R^3\times SO(3)$ be the pose of the current camera frame expressed in the desired camera frame, and $\boldsymbol\theta=\theta\mathbf u=\log(\mathbf R)$ with $\theta\in[0,\pi)$. The camera observes $N$ points with depths $Z_i>0$ and normalised image coordinates $\mathbf s\in\mathbb R^{2N}$; $\mathbf e_s=\mathbf s-\mathbf s^*$ and $\mathbf L_s$ is the interaction matrix built with the true depths~\cite{chaumette2006visual}. For a camera twist $\mathbf v=(\boldsymbol\upsilon,\boldsymbol\omega)$ expressed in the current frame, $\dot{\mathbf s}=\mathbf L_s\mathbf v$, $\dot{\mathbf t}=\mathbf R\boldsymbol\upsilon$ and $\dot{\boldsymbol\theta}=\mathbf J_r^{-1}(\boldsymbol\theta)\boldsymbol\omega$, where $\mathbf J_r$ is the right Jacobian of $SO(3)$. We write $\mathbf e_p=(\mathbf t,\boldsymbol\theta)$ and $\mathbf J_p=\mathrm{blkdiag}(\mathbf R,\mathbf J_r^{-1})$.

The hybrid cost is
\begin{equation}\label{eq:cost}
E_h=\tfrac12\|\mathbf e_s\|^2+\tfrac{\rho}{2}\big(\|\mathbf t\|^2/\bar Z^2+\theta^2\big),
\end{equation}
where $\bar Z$ is the mean depth of the points at the desired pose, so that $\rho$ is dimensionless. With $\mathbf D=\mathrm{blkdiag}(\bar Z^{-2}\mathbf I_3,\mathbf I_3)$, its gradient with respect to the camera twist is
\begin{equation}\label{eq:grad}
\mathbf g=\mathbf L_s^\top\mathbf e_s+\rho\,\mathbf J_p^\top\mathbf D\,\mathbf e_p
=\mathbf L_s^\top\mathbf e_s+\rho\big(\mathbf R^\top\mathbf t/\bar Z^2,\ \boldsymbol\theta\big),
\end{equation}
using $\mathbf J_r^{-\top}\boldsymbol\theta=\boldsymbol\theta$. The law studied here is the weighted Gauss--Newton step
\begin{equation}\label{eq:law}
\mathbf v=-\lambda\,\mathbf G^{-1}\mathbf g,\qquad \mathbf G=\mathbf L_s^\top\mathbf L_s+\rho\,\mathbf J_p^\top\mathbf D\,\mathbf J_p .
\end{equation}
It is the law of~\cite{hafez2014} with constant weights $(\lambda_1,\lambda_2)$ placed inside the pseudo-inverse and $\rho=\lambda_2^2/\lambda_1^2$ after normalising translation by $\bar Z$. It is also the weighted law of~\cite{kermorgant2014} with constant weights. At $\rho=0$ it reduces to IBVS with the current interaction matrix, the ``perfect approximation'' class of~\cite{colotti2024}.

\subsection{Gradient-flow structure}
\begin{proposition}\label{prop:flow}
Let $\rho>0$. On the set where all $Z_i>0$ and $\theta<\pi$, $\mathbf G\succeq\rho\mathbf D\succ0$. Along~\eqref{eq:law}, $\dot E_h=-\lambda\,\mathbf g^\top\mathbf G^{-1}\mathbf g\le0$, with equality if and only if $\mathbf g=\mathbf 0$. Moreover $E_h\ge\rho\|\mathbf t\|^2/(2\bar Z^2)$, so sublevel sets of $E_h$ are bounded in translation.
\end{proposition}
\begin{proof}
$\mathbf J_p^\top\mathbf D\mathbf J_p=\mathrm{blkdiag}(\bar Z^{-2}\mathbf I_3,\ \mathbf J_r^{-\top}\mathbf J_r^{-1})$. The singular values of $\mathbf J_r^{-1}$ are $1$ (along $\mathbf u$) and $(\theta/2)/\sin(\theta/2)\ge1$, both finite for $\theta<\pi$, so $\mathbf J_r^{-\top}\mathbf J_r^{-1}\succeq\mathbf I_3$ and $\mathbf G\succeq\rho\mathbf D$. Since $\mathbf g$ is the gradient of $E_h$ along the twist, $\dot E_h=\mathbf g^\top\mathbf v$. The bound on $E_h$ follows from~\eqref{eq:cost}.
\end{proof}

Equilibria of~\eqref{eq:law} are therefore exactly the critical points of $E_h$. Writing the condition $\mathbf g=0$ as $\mathbf L_s^\top\mathbf e_s=-\rho\,\mathbf J_p^\top\mathbf D\,\mathbf e_p$ shows why the two blocks need not vanish separately: a spurious equilibrium only needs the image and pose terms to cancel. Because $\mathbf G\succ0$, the linearisation $-\lambda\mathbf G^{-1}\mathbf H$ at an equilibrium, with $\mathbf H$ the Hessian of $E_h$, is similar to $-\lambda\mathbf G^{-1/2}\mathbf H\mathbf G^{-1/2}$. Its number of unstable eigenvalues, the \emph{index}, therefore equals the number of negative eigenvalues of $\mathbf H$. Index 0 is a local minimum, and index $k\ge1$ a saddle with a $(6-k)$-dimensional stable manifold. Index-1 saddles bound regions of attraction~\cite{chiang1988}.

Two features of the domain matter below. The term $\theta^2$ is continuous but not differentiable at $\theta=\pi$, the cut locus of $\log$, so~\eqref{eq:law} is discontinuous there; a smooth feedback cannot globally stabilise a point on $SO(3)$~\cite{bhat2000}. Proposition~\ref{prop:flow} also does not prevent a trajectory from reaching the boundary $Z_i=0$.

\subsection{Why a threshold is unavoidable}
\begin{proposition}\label{prop:persist}
Let $\mathbf x_m$ be a local minimum of the IBVS cost $E_s=\tfrac12\|\mathbf e_s\|^2$ with all $Z_i>0$, $\theta<\pi$ and nonsingular Hessian. Then there exist $\bar\rho>0$ and a smooth curve $\mathbf x(\rho)$, $\rho\in[0,\bar\rho)$, of nondegenerate local minima of $E_h$ with $\mathbf x(0)=\mathbf x_m$.
\end{proposition}
\begin{proof}
$\mathbf g(\mathbf x,\rho)$ is smooth near $(\mathbf x_m,0)$ and $\partial_{\mathbf x}\mathbf g(\mathbf x_m,0)$ is the Hessian of $E_s$, which is positive definite. The implicit function theorem gives the curve, and positive definiteness of the Hessian persists by continuity.
\end{proof}

Hence no hybrid law of the form~\eqref{eq:law} with sufficiently small $\rho$ removes an IBVS minimum. Along a branch of critical points the index changes only when an eigenvalue of $\mathbf H$ crosses zero, so a branch of minima can end in only two ways~\cite{kuznetsov2004}. It can meet a fold, where it merges with a saddle (a saddle-node bifurcation), or it can leave the domain through $Z_i\to0$ or $\theta\to\pi$. The rest of the letter measures which of these occurs and at what $\rho$.

\section{Numerical Method}\label{sec:method}

\emph{Geometries.} We use Cases 1a, 1b (four non-coplanar points) and 2a, 2b (four coplanar points) exactly as given in Table~IV of~\cite{colotti2024}. We also use Ex.~1 of~\cite{pascual2021}, with the desired camera at the singular position offset by $(-0.35,-0.35,0)$\,m and oriented to centre the points. The orientation rule of~\cite{pascual2021} is described only in words, so our look-at implementation is an assumption.

\emph{Equilibria.} We solve $\mathbf g=\mathbf 0$ with two complementary searches. The first is a multi-start Levenberg--Marquardt (LM) search from 600--900 starts, with translation scales log-uniform in $[0.05,16]\bar Z$ and uniformly random rotations, followed by Newton polishing. The second is a vectorised LM search over $5\times10^4$ to $1.5\times10^5$ starts. A root is kept if $\|\mathbf g\|<10^{-8}$, all $Z_i>0.02\bar Z$, $\theta<\pi$ and $\|\mathbf t\|<10^3\bar Z$, and is then verified with an independent implementation of~\eqref{eq:grad}. Verified residuals are near $10^{-15}$. The index is computed from a finite-difference Hessian.

\emph{Continuation.} Each branch is followed by pseudo-arclength continuation~\cite{allgower2003} in $(\mathbf t/\bar Z,\boldsymbol\theta,\mu)$ with $\mu=\log_{10}\rho$. Steps are at most 0.15, the corrector is Newton's method, and a step is rejected if the corrected point moves more than 1.5 times the step length (this prevents jumps onto the branch of the desired pose). A fold is detected where $d\mu/ds$ changes sign.

\emph{Simulation.} Equation~\eqref{eq:law} is integrated with $\lambda=1$ by explicit Euler steps of 0.2, and every failure is rechecked with steps down to $10^{-3}$ or with an adaptive step. A run fails if a depth falls below $10^{-6}\bar Z$.

\section{Results}\label{sec:results}

\subsection{Validation against certified equilibria}
At $\rho=0$ the union of the two searches recovers exactly the equilibrium counts that~\cite{colotti2024} certified with computer algebra (Table~\ref{tab:valid}). Neither search alone was complete. The vectorised search missed the far saddles of 1a and 1b, and the multi-start search missed the far saddle of 2a and the saddle of 2b. All later searches therefore use both.

\begin{table}[t]
\caption{Equilibria of IBVS ($\rho=0$) on the benchmark cases of~\cite{colotti2024}: found by the combined search / certified in~\cite{colotti2024}. Distances in units of $\bar Z$.}
\label{tab:valid}
\centering\small
\begin{tabular}{@{}lccl@{}}
\toprule
Case & Stable & Saddles & Saddle distances \\
\midrule
1a & 2/2 & 2/2 & 0.79, 11.8 \\
1b & 2/2 & 2/2 & 1.68, 5.64 \\
2a & 2/2 & 2/2 & 0.70, 4.48 \\
2b & 1/1 & 1/1 & 2.94 (at $176^\circ$) \\
\bottomrule
\end{tabular}
\end{table}

\subsection{Saddle-node destruction of the IBVS minima}
\begin{figure*}[t]
\centering
\includegraphics[width=\textwidth]{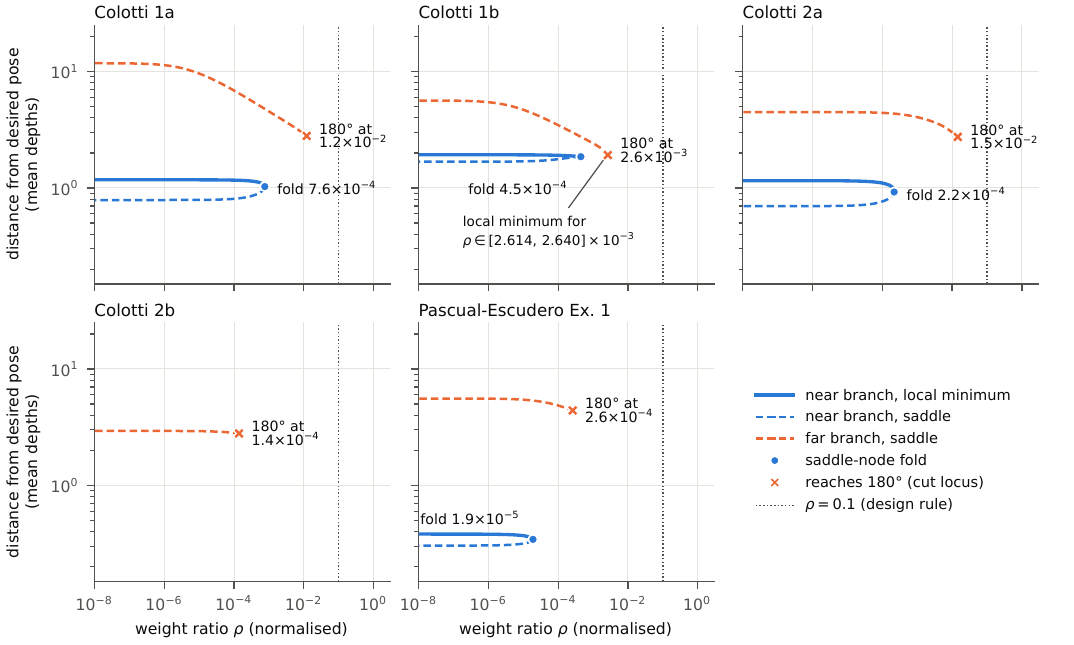}
\caption{Equilibrium branches of~\eqref{eq:law} against the normalised weight $\rho$. Solid: local minimum; dashed: saddle; the desired pose (distance 0) is omitted. Blue: the IBVS local minimum merges with the nearby IBVS saddle at a fold (dot). Orange: the far IBVS saddle moves toward $180^\circ$ rotation and leaves through the cut locus (cross). In Case 1b the far branch also carries a local minimum for $\rho\in[2.614,2.640]\times10^{-3}$. Dotted: $\rho=0.1$, the lower end of the design range.}
\label{fig:bif}
\end{figure*}

Figure~\ref{fig:bif} shows every branch traced from $\rho=10^{-8}$. In all four geometries with an IBVS local minimum, the minimum barely moves until close to a critical $\rho$. There it meets a saddle, the Hessian's smallest eigenvalue changes sign, and the branch turns back to $\rho\to0$ as an index-1 saddle. That saddle is exactly the near IBVS saddle of Table~\ref{tab:valid} (Table~\ref{tab:fold}). The minima are shallow ($E_s\approx6\times10^{-4}$ in Case 1a), which is why such small weights remove them. For every $\rho$ above the fold, the local minimum no longer exists.

\begin{table}[t]
\caption{Fold of each IBVS local minimum. Distance in $\bar Z$, rotation in degrees.}
\label{tab:fold}
\centering\footnotesize
\setlength{\tabcolsep}{3pt}
\begin{tabular}{@{}lccc@{}}
\toprule
Geometry & Fold $\rho$ & Minimum at $\rho=0$ & Saddle it merges with \\
\midrule
Case 1a & $7.6\times10^{-4}$ & 1.175, 64.0 & 0.788, 38.9 \\
Case 1b & $4.5\times10^{-4}$ & 1.926, 138.1 & 1.681, 74.9 \\
Case 2a & $2.2\times10^{-4}$ & 1.155, 46.9 & 0.698, 27.3 \\
Ex.~1 of~\cite{pascual2021} & $1.9\times10^{-5}$ & 0.382, 21.8 & 0.304, 17.2 \\
\bottomrule
\end{tabular}
\end{table}

\subsection{Far saddles and the second threshold}
\begin{figure}[t]
\centering
\includegraphics[width=\columnwidth]{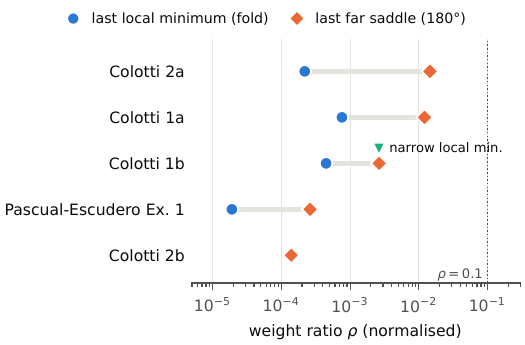}
\caption{The two thresholds. Blue: $\rho$ above which no IBVS local minimum remains (fold). Orange: $\rho$ above which no far saddle remains (exit at $180^\circ$). Case 2b has no IBVS local minimum. The triangle marks the narrow window of Section~\ref{sec:exceptions}. Dotted: $\rho=0.1$, the lower end of the design range.}
\label{fig:thr}
\end{figure}

Each far IBVS saddle is pushed toward $180^\circ$ as $\rho$ grows and leaves through the cut locus rather than merging with another equilibrium. This happens at $\rho=1.2\times10^{-2}$ (1a), $1.5\times10^{-2}$ (2a), $2.6\times10^{-3}$ (1b), $2.6\times10^{-4}$ (Ex.~1) and $1.4\times10^{-4}$ (2b). Fig.~\ref{fig:thr} sets the two thresholds side by side. Searches with both methods at fixed $\rho$ agree (Table~\ref{tab:spur}). For $\rho\ge0.1$ no spurious equilibrium was found in any geometry. These far saddles sit at large distances and rotations, consistent with the camera retreat of IBVS for large rotations about the optical axis~\cite{chaumette1998potential}.

\begin{table}[t]
\caption{Spurious equilibria of~\eqref{eq:law} found by both searches: distance in $\bar Z$, rotation, index.}
\label{tab:spur}
\centering\footnotesize
\setlength{\tabcolsep}{3pt}
\begin{tabular}{@{}lll@{}}
\toprule
Case & $\rho=10^{-3}$ & $\rho=10^{-2}$ \\
\midrule
1a & 4.54, $160^\circ$, 1; 5.28, $174^\circ$, 2 & 2.92, $177^\circ$, 1 \\
1b & 2.42, $144^\circ$, 1 & none \\
2a & 4.06, $163^\circ$, 1; 7.20, $160^\circ$, 2 & 3.00, $175^\circ$, 1; 3.15, $180^\circ$, 2 \\
2b, Ex.~1 & none & none \\
\bottomrule
\end{tabular}
\end{table}

\subsection{Exceptions}\label{sec:exceptions}
\emph{A narrow window.} In Case 1b the far branch folds just before reaching $180^\circ$, creating a genuine local minimum at distance $1.89\bar Z$ and rotation $178^\circ$ for $\rho\in[2.614,2.640]\times10^{-3}$. All 48 perturbed starts (perturbation sizes up to 0.03) returned to it. Outside this window, starts placed at the same location converged to the desired pose for each of nine values of $\rho$ between $5\times10^{-4}$ and $3\times10^{-2}$. We tested only that location, not the whole cut locus.

\begin{figure}[t]
\centering
\includegraphics[width=\columnwidth]{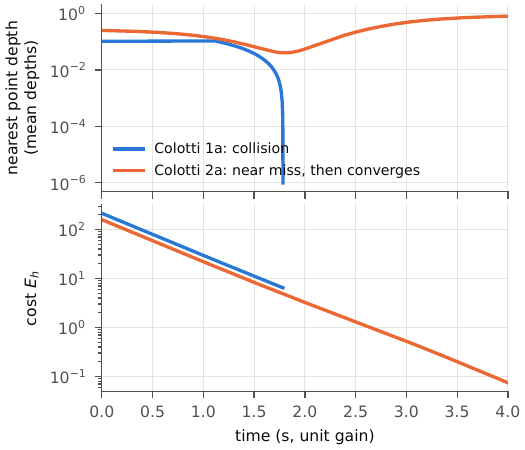}
\caption{Collision versus near miss at $\rho=0.1$, integrated with an adaptive step. Top: depth of the nearest object point. Bottom: hybrid cost, which decreases in both runs.}
\label{fig:col}
\end{figure}

\emph{A collision.} Of 2000 runs from random starts at $\rho=0.1$ and $1$, one failed (Case 1a, $\rho=0.1$). It starts with a point $0.10\bar Z$ from the camera plane and a rotation of $101.5^\circ$. As Fig.~\ref{fig:col} shows, $E_h$ decreases throughout, yet the camera centre moves along that point's viewing ray until the depth vanishes at $t\approx1.78$, with $E_h\approx6$. A second run that first appeared to fail only came within $0.04\bar Z$ of a point and then converged. Proposition~\ref{prop:flow} therefore gives a region of attraction only below the infimum of $E_h$ on the depth boundary, as well as below the lowest spurious critical value.

\subsection{Comparison with per-feature weighting}
For the weighted scheme of~\cite{kermorgant2011visibility,kermorgant2014} (PBVS plus 2D weights that grow near the image border), both searches found no spurious equilibrium in ten configurations: the five geometries, each with the border at 1.3 and 2.5 times the largest desired image coordinate. The IBVS minima of 1a, 1b and 2a lie inside the safe image area, where that law reduces to PBVS, and starts placed at them converged. The safe area uses the margin $0.05$ of~\cite{kermorgant2011visibility}; since the benchmarks specify no image size, the two border positions are our choice.

\subsection{Robustness}
\emph{Depth-estimation error.} When the controller uses $\hat Z_i=Z_i(1+\delta_i)$ in $\mathbf L_s$, the law is no longer a gradient flow, but its equilibria and folds can still be followed. A uniform bias of $\pm10$--$30\%$ moves the fold of 1a only to $[6.2,8.7]\times10^{-4}$ and that of 2a to $[1.8,2.7]\times10^{-4}$. Independent per-point errors were tested with five draws each at $\pm10\%$, $\pm20\%$ and $\pm30\%$. They removed the minimum entirely in 3 of 15 draws (1a) and 4 of 15 (2a). Otherwise they raised the fold to at most $1.9\times10^{-2}$ (1a, $\pm30\%$) and $1.2\times10^{-2}$ (2a), still below $0.1$ (Table~\ref{tab:bias}).

\begin{table}[t]
\caption{Fold $\rho$ under depth-estimation error, in units of $10^{-3}$ (5 draws per random level; ``none'': draws with no minimum).}
\label{tab:bias}
\centering\footnotesize
\setlength{\tabcolsep}{4pt}
\begin{tabular}{@{}lll@{}}
\toprule
Depth error & Case 1a & Case 2a \\
\midrule
none & 0.76 & 0.22 \\
uniform $\pm10$--$30\%$ & 0.62--0.87 & 0.18--0.27 \\
random $\pm10\%$ & 0.45--2.7 (1 none) & 0.12--1.2 (1 none) \\
random $\pm20\%$ & 1.6--5.3 (1 none) & 5.2--5.5 (2 none) \\
random $\pm30\%$ & 1.2--19 (1 none) & 1.1--12 (1 none) \\
\bottomrule
\end{tabular}
\end{table}

\emph{Noise.} For each of 1a and 2a we took 60 starts that noise-free IBVS sends to its local minimum. We added image noise of $\sigma$ pixels ($f=800$\,px) and pose-estimate noise of $0.2\%$ of $\bar Z$ and $0.1^\circ$ per pixel of $\sigma$. With $\sigma=1$\,px every result matched the noise-free one. With $\sigma=3$\,px and $\rho$ at $2\times$ and $10\times$ the fold, $0.1$ and $1$, all 60 runs reached the desired pose; their time-averaged end states were within $1.2\%$ of $\bar Z$ and $0.5^\circ$. Below the fold ($0.5\times$) at $\sigma=3$\,px, 38 (1a) and 36 (2a) runs still stopped at the minimum. Noise thus hardly helps a run escape, so the threshold must be met by design.

\subsection{Share of starts that reach the goal, and the cost of a large weight}\label{sec:share}
\begin{figure}[t]
\centering
\includegraphics[width=\columnwidth]{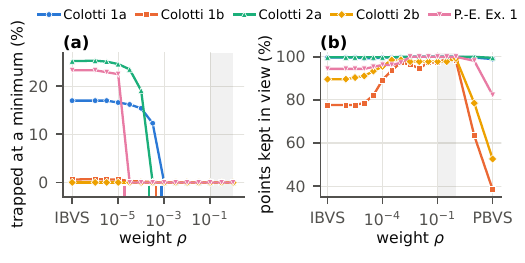}
\caption{(a) Share of 1000 random starts per geometry trapped at a local minimum; ticks on the axis mark the folds of Table~\ref{tab:fold}. (b) Share of visible starts whose points all stay inside a border of 1.3 times the largest desired image coordinate; IBVS and PBVS at the ends. Shaded: $0.1\le\rho\le1$.}
\label{fig:share}
\end{figure}

Equilibria say where a run can stop, not how often it does. We therefore integrated the law from 1000 random feasible starts per geometry, the same starts at every $\rho$, with the camera centre within $1.5\bar Z$ of the goal and a rotation of up to $126^\circ$. Runs that came within $0.05\bar Z$ of an object point were re-integrated with the adaptive step of Fig.~\ref{fig:col}. Fig.~\ref{fig:share}(a) shows the share trapped at a local minimum. IBVS is trapped from 17\% (1a), 25\% (2a), 23\% (Ex.~1) and 0.6\% (1b) of the starts; 2b has no minimum. As $\rho$ grows the share falls by at most a third, then drops to zero between the two sampled weights that bracket each fold. The fold, not a gradual erosion of the basin, therefore decides convergence. All other runs reached the goal, except 0 to 3 collisions per 1000 at $\rho<0.1$, 2 of 5000 at $\rho=0.1$ and none at $\rho=1$.

Does a large weight cost anything? We took 500 starts per geometry with every point in front of the camera and within 2.5 times the largest desired image coordinate. Among those that start inside the tighter border of 1.3 times that coordinate, we recorded whether every point stayed inside it. Fig.~\ref{fig:share}(b) shows a window. Small weights inherit the image excursions of IBVS near $180^\circ$ rotations: in Case 1b only 78\% of IBVS runs keep the points in view. Large weights inherit the indifference of PBVS to the image: 63\% at $\rho=10$ and 38\% for pure PBVS in Case 1b. For $0.1\le\rho\le1$, at least 97\% of runs keep all points in view in every geometry. The median camera path also shortens, from $1.54$--$1.85\bar Z$ for IBVS to $1.33$--$1.46\bar Z$ at $\rho=0.1$, with no further gain beyond. For this normalised cost the design rule is therefore better stated as $0.1\le\rho\le1$.

\section{Robot-in-the-Loop Simulation}\label{sec:sil}
The analysis above assumes exact features, exact depths and a free-flying camera. To test it under the conditions of a real cell, we close the loop through a simulated 7-DOF arm and a full vision pipeline.

\emph{Setup.} A Franka Emika Panda arm is modelled kinematically with its published modified Denavit--Hartenberg parameters, joint limits and joint-velocity limits~\cite{franka_fci}. A camera is mounted on the flange with an offset of 60\,mm and a $45^\circ$ roll. Its image is $800\times600$\,px with $f=330$\,px and radial distortion $(k_1,k_2)=(-0.10,0.02)$. Each frame is rendered from the true arm pose: the four object points are discs of 4\,mm radius, anti-aliased, blurred ($\sigma=0.8$\,px) and corrupted with noise of 2 grey levels. The dots are found by thresholding and intensity-weighted centroids, associated over time by the Hungarian algorithm, and undistorted with the believed calibration. The depths and the pose error are obtained from OpenCV's solvePnP. Each frame, PnP is both refined from the previous estimate and solved afresh (SQPnP, then iterative refinement), and the solution with the lower reprojection error is kept; the reason is given under \emph{Calibration errors} below. In isolation, centroids are accurate to 0.04\,px and PnP to 0.2\,mm and $0.04^\circ$. The loop runs at 30\,Hz with one frame of latency. Joints follow the commanded velocity through a 20\,ms first-order lag and saturate at their limits; camera velocity is limited to 0.25\,m/s and 0.6\,rad/s, the gain is $\lambda=0.8$, and joint centring acts in the null space. The desired image is taught by placing the arm at the desired pose and recording it, as in a real cell. A run has converged when the image error stays below 0.5\,px for 1\,s, and is stuck when the commanded velocity vanishes for 3\,s with an image error above 2\,px.

\emph{Scenes.} We use Cases 1a and 2a of~\cite{colotti2024} and Ex.~1 of~\cite{pascual2021}, each scaled to a mean desired depth of 0.20\,m. The desired view of Case 2a sees the object far off-axis (normalised image coordinates down to $-1.1$), so for that case the sensor is enlarged to $1280\times960$\,px with the same lens. For Case 1a, starts place the camera above the object, looking at it within $10^\circ$, with all dots in view. For Case 2a and Ex.~1, whose minima have smaller basins, starts are drawn around the local minimum (offsets of 0.25--0.9$\bar Z$ and $10$--$50^\circ$). In every case we keep starts that ideal IBVS sends to the local minimum (the \emph{basin} set) and starts that it sends to the goal (the \emph{control} set). In Case 2a and Ex.~1, image noise and blur are applied only within a few pixels of each dot; elsewhere (background 40, noise s.d.\ 2) no pixel can reach the detection threshold of 130, so detection is unaffected and rendering is about 40 times faster.

\emph{The arm can hide the minimum.} In our first placement for Case 1a, IBVS heading for the minimum drove the arm into an elbow singularity, and the outcomes reflected the arm rather than the law. We therefore chose, for each case, a placement in which the arm can follow the ideal IBVS paths (desired camera at $(0.38,0,0.40)$\,m in the base frame, rolled $270^\circ$, $315^\circ$ and $0^\circ$ for Cases 1a, 2a and Ex.~1). We kept only starts whose ideal IBVS path stays at least 0.15\,rad from every joint limit and away from singularities ($\sigma_{\min}(\mathbf J)\ge0.03$). For Case 1a this filter rejected 353 of the 718 starts that passed the other checks, and in the Case 1a placement every basin start of Case 2a and Ex.~1 failed it. On a real arm, therefore, workspace limits can make a trap appear or disappear.

\begin{table}[t]
\caption{Robot-in-the-loop results from the basin starts with ideal calibration: converged / trapped at the local minimum. Remaining runs lost a feature; none reached a joint limit. $\rho_f$ is each case's fold (Table~\ref{tab:fold}).}
\label{tab:sil}
\centering\footnotesize
\setlength{\tabcolsep}{4pt}
\begin{tabular}{@{}lccc@{}}
\toprule
Controller & Case 1a (100) & Case 2a (60) & Ex.~1 (60) \\
\midrule
IBVS & 0 / 99 & 0 / 60 & 0 / 60 \\
Hybrid, $\rho=0.5\rho_f$ & 24 / 75 & 2 / 58 & 0 / 60 \\
Hybrid, $\rho=2\rho_f$ & 99 / 0 & 60 / 0 & 60 / 0 \\
Hybrid, $\rho=0.1$ & 100 / 0 & 60 / 0 & 60 / 0 \\
Hybrid, $\rho=1$ & 100 / 0 & 60 / 0 & 60 / 0 \\
PBVS & 91 / 0 & 59 / 0 & 60 / 0 \\
\bottomrule
\end{tabular}
\end{table}

\begin{figure*}[t]
\centering
\includegraphics[width=\textwidth]{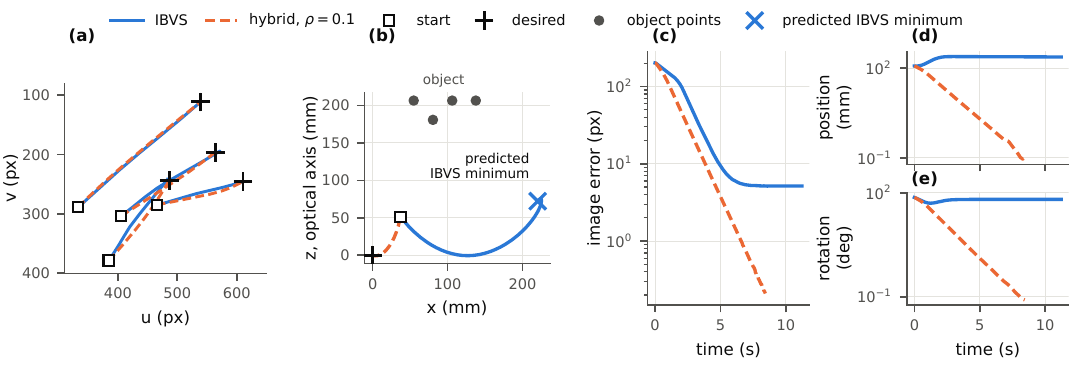}
\caption{Robot-in-the-loop run from one Case 1a basin start: IBVS and the hybrid law with $\rho=0.1$. (a) Image paths of the four dots, cropped to the region they occupy. (b) Camera path seen from above, in the desired camera frame. (c) Image error. (d), (e) True position and rotation error of the camera. IBVS stops with an image error of 5\,px while the camera is 235\,mm and $64^\circ$ from the desired pose, 0.09\,mm from the minimum predicted by the analysis. The hybrid law converges to 0.1\,mm and $0.08^\circ$.}
\label{fig:sil}
\end{figure*}

\emph{Results with ideal calibration.} Table~\ref{tab:sil} confirms the analysis in all three geometries. IBVS stopped at the predicted minimum in every basin start except one Case 1a start that lost a feature. As Fig.~\ref{fig:sil} shows, such a stop is easy to mistake for convergence: the image error is a few pixels while the pose error is large, and the camera rests where the analysis predicts the minimum. Below the fold, the hybrid law behaved like IBVS. Its trapped runs ended at the minimum predicted for that $\rho$: within $10^{-3}\bar Z$ for 12 rechecked Case 1a runs and within $4\times10^{-3}\bar Z$ for 6 rechecked Case 2a runs. At twice the fold it converged in every basin start but one Case 1a start that lost a feature, and at $\rho=0.1$ and $\rho=1$ it converged in all 220. On the control sets it converged in all 60 starts (Case 1a) and all 40 (Case 2a and Ex.~1) at every $\rho$, so it does not spoil the starts IBVS already handles. PBVS converged in 91 of 100, 59 of 60 and 60 of 60 basin starts; its failures were all feature losses, which the image term of the hybrid law prevents.

\begin{table}[t]
\caption{Eight random calibration-error draws per case (focal length $\pm3\%$, principal point $\pm5$\,px per axis, $k_1\pm20\%$, hand--eye $1^\circ$ and 5\,mm in random directions), 8 basin starts each: converged / not converged. Draws in which IBVS was never trapped are listed.}
\label{tab:calib}
\centering\footnotesize
\setlength{\tabcolsep}{4pt}
\begin{tabular}{@{}lccc@{}}
\toprule
Controller & Case 1a & Case 2a & Ex.~1 \\
\midrule
IBVS & 0 / 64 & 12 / 52 & 16 / 48 \\
\quad draws with no trap & none & 1 of 8 & 2 of 8 \\
Hybrid, $\rho=0.1$ & 64 / 0 & 64 / 0 & 64 / 0 \\
\bottomrule
\end{tabular}
\end{table}

\emph{Calibration errors.} Table~\ref{tab:calib} repeats eight basin starts per case under eight random calibration errors. IBVS was trapped in almost every run; its non-converged runs stopped or were still crawling after 40\,s, away from the goal. In Case 2a and Ex.~1, however, some draws removed the minimum altogether, and IBVS then converged from every start. These minima are shallow (Ex.~1 has the smallest fold, $1.9\times10^{-5}$), and a perturbed model can remove them, as the depth errors of Table~\ref{tab:bias} did. Whether IBVS escapes therefore depends on the particular calibration error, which a user does not know. The hybrid law with $\rho=0.1$ converged in all 192 runs. This required care in the pose estimator. When each frame's PnP was only refined from the previous estimate, miscalibration and the planar target let it drift smoothly to a wrong solution, up to $160^\circ$ off, and in one Case 2a draw only 5 of 8 hybrid runs converged. Solving PnP afresh every frame as well, and keeping the solution with the lower reprojection error, removed every such failure; all results reported here use this safeguard. It also removed the few joint-limit and most feature-loss failures seen without it. Hybrid and PBVS laws inherit the failure modes of their pose estimator, and a deployment should guard against them. With a fixed error set (focal $+3\%$, principal point $(5,-4)$\,px, $k_1+20\%$, hand--eye $1^\circ$ and 5\,mm), converged runs ended with median true pose errors of 0.45--0.64\,mm and 0.08--0.18$^\circ$ across the three cases.

\section{Discussion}\label{sec:discussion}
The results explain why weighted 2D/3D laws are observed to avoid IBVS minima. The minima of image-point IBVS are shallow, and an arbitrarily small pose term cannot remove them (Proposition~\ref{prop:persist}). A pose term a few times larger than the fold removes them through a saddle-node. A larger term, at most $1.5\times10^{-2}$ in our geometries, also removes the far saddles associated with retreat. In every geometry and perturbation we tested, $\rho\ge0.1$ (normalised) left only the desired equilibrium. Too large a weight, however, gives up the image term's hold on visibility (Fig.~\ref{fig:share}(b)). We therefore propose $0.1\le\rho\le1$ as a design rule. The same analysis locates the gap in the earlier argument~\cite{hafez2007}: an equilibrium of $E_h$ needs only the weighted sum of the image and pose gradient terms to vanish, and the IBVS minima remain such equilibria for every weight ratio below the fold.

\emph{Choosing the weight in practice.} Three steps follow from the results. First, divide the translation error by the mean desired depth $\bar Z$, so that $\rho$ compares like with like across scenes; the folds of all five geometries then lie between $10^{-5}$ and $10^{-3}$, although their image extents and object shapes differ widely. Second, take $\rho$ in $[0.1,1]$: two decades above the largest fold, which absorbs the depth errors and miscalibration tested here, and below the weights at which points leave the image. Third, for an unusual geometry or a different pose metric, compute the fold directly by one continuation of each IBVS minimum in $\rho$, starting from the minima found by the searches of Section~\ref{sec:method}. Because the share of trapped starts drops to zero at the fold (Fig.~\ref{fig:share}(a)), the fold alone gives the margin of a chosen $\rho$.

The study has limits. The equilibrium sets are computed numerically and are validated against certified counts only at $\rho=0$. Five geometries with four points do not span all configurations. The rotation error $\theta\mathbf u$ makes the law discontinuous at the cut locus, where the narrow minimum of Case 1b lives. We consider constant weights only, whereas~\cite{hafez2014,kermorgant2014} vary them with the state. The experiment of Section~\ref{sec:sil} uses a kinematic arm model and synthetic images without lighting, occlusion or motion blur, and covers three geometries; it does not replace a hardware test. Turning the threshold into a certified bound, using a smooth rotation error, and handling state-dependent weights are left for future work.

\section{Conclusion}
For a hybrid 2D/3D visual servoing law written as a weighted gradient flow, every nondegenerate IBVS local minimum survives small 3D weights. In all tested geometries it is destroyed at a small, computable weight by a saddle-node with a nearby saddle. A second, larger threshold removes the far saddles through the rotation cut locus. The design range $0.1\le\rho\le1$ removes every trap while keeping the points in view; it is robust to depth errors and image noise, and it holds when the loop is closed through a simulated arm, real image processing and miscalibration. The two exceptions we found, a narrow minimum near $180^\circ$ and a rare collision, mark what a certified region of attraction must exclude.

\section*{Acknowledgment}
% Required by IEEE policy on AI-generated content; the author should confirm or adjust this statement.
The author used  (Anthropic; Claude Opus 5.5) to write the code for the numerical analysis and the robot-in-the-loop simulation, to produce the figures and the supplementary video, and to proofread and edit the text of the manuscript. The author takes full responsibility for the manuscript's content.

\bibliographystyle{IEEEtran}
\bibliography{refs}

\end{document}